\documentclass{article}
\usepackage{microtype}
\usepackage{graphicx}
\usepackage{booktabs}
\usepackage[hyperfootnotes=false]{hyperref}

\usepackage[preprint]{icml2027}
\usepackage{amsmath,amssymb}
\usepackage{amsthm}
\newtheorem{theorem}{Theorem}
\newtheorem{assumption}{Assumption}
\newtheorem*{directionlemma}{Lemma}
\newtheorem*{directioncorollary}{Corollary}
\newtheorem*{anglelemma}{Lemma}
\newtheorem*{directionrestatement}{Theorem~\ref{thm:direction}}
\newtheorem*{errorrestatement}{Theorem~\ref{thm:angle-error}}
\usepackage{array,multirow,placeins,xurl}
\usepackage{algorithm,algorithmic}
\renewcommand{\algorithmicrequire}{\textbf{Input}}
\renewcommand{\algorithmicensure}{\textbf{Output}}
\usepackage[capitalize,noabbrev]{cleveref}
\setcitestyle{citesep={,},yysep={,}}
\usepackage{xcolor}
\usepackage[normalem]{ulem}
\definecolor{removed}{RGB}{205,35,35}
\definecolor{added}{RGB}{125,40,190}

\newcommand{\tabstyle}{\small\setlength{\tabcolsep}{1.5pt}\renewcommand{\arraystretch}{1.06}}

\icmltitlerunning{CONO: Chain of Neural Operators}
\hypersetup{pdftitle={CONO: Chain of Neural Operators},pdfsubject={Preprint}}
\begin{document}
\twocolumn[
\icmltitle{CONO: Chain of Neural Operators}
\icmlsetsymbol{equal}{*}
\begin{icmlauthorlist}
\icmlauthor{Maosen Tang}{equal,cornell}
\icmlauthor{Ning Wang}{equal,cornell}
\icmlauthor{Zhengxin Zhang}{equal,cornell}
\icmlauthor{Yifu Wang}{cornell}
\icmlauthor{Claire Cardie}{cornell}
\icmlauthor{Sainyam Galhotra}{cornell}
\icmlauthor{Alex Townsend}{cornell}
\end{icmlauthorlist}
\icmlaffiliation{cornell}{Cornell University}
\icmlcorrespondingauthor{Maosen Tang}{mt872@cornell.edu}
\icmlcorrespondingauthor{Ning Wang}{nw366@cornell.edu}
\icmlcorrespondingauthor{Zhengxin Zhang}{zz865@cornell.edu}
\icmlkeywords{neural operators, recurrent networks, learned feedback, parameter sharing}
\vskip\dimexpr 0.3in-\baselineskip\relax
]
\printAffiliationsAndNotice{\icmlEqualContribution}
\begin{abstract}
Neural operators learn the solution operators of partial differential equations (PDEs) from data. Adding layers could reduce underfitting but could also lead to overfitting. Prior work reduces overfitting by sharing weights across layers. However, a PDE is defined by differential operators, which depend on the direction in which the solution varies around each point. Shared layers do not preserve this direction. We prove that the angular error of this direction is positively correlated with the test error under certain conditions, which motivates us to investigate whether restoring this direction reduces the test error. We introduce Chain of Neural Operators (CONO), a plug-in method that lets shared layers use their intermediate predictions to restore this direction more accurately. CONO applies the same layers of a neural operator for several passes. After each pass, a convolutional checker captures the direction of the intermediate prediction, and a feedback map converts its output into updates to the inputs of the next pass. We evaluate CONO by plugging it into four neural operators on six PDEs, which cover steady-state solutions, solutions at a final time and autoregressive rollouts. CONO both improves the direction of their predictions and lowers their test error in 16 of 20 valid comparisons, and it lowers the test error by 10.0--94.0\% in 18 of them. An operator with CONO also achieves the lowest error on all of these PDEs. When we vary the checker, we observe a positive correlation between the angular error of this direction and the test error, in agreement with our theoretical analysis. CONO is also robust across neural operators of different depths. Each operator with CONO achieves these results with 25--71\% of its original parameters.
\end{abstract}

\section{Introduction}
\label{sec:introduction}

Neural operators learn the solution operators of partial differential equations (PDEs) from data~\citep{kovachki2023neural}. Fourier neural operators (FNOs) and Transformer-based operators are widely used for steady-state and time-dependent PDEs~\citep{li2021fourier,hao2023gnot,wu2024transolver}. A neural operator is a composition of integral operator layers and nonlinear activation functions. A numerical solver obtains the solution of a PDE by iterating under one governing equation. A shallow neural operator has too few layers to represent these iterations, so it underfits. A deeper operator has enough layers and often performs better~\citep{kovachki2023neural,tran2023factorized}. However, its additional layers can also fit individual training solutions instead of the governing equation that all solutions share, so it overfits~\citep{you2022implicit}.

\begin{figure*}[!t]
\centering
\includegraphics[width=0.88\textwidth]{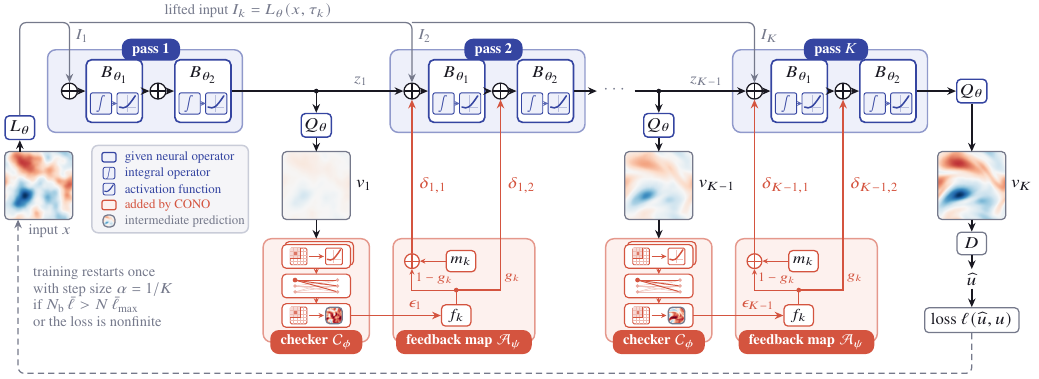}
\caption{Overview of CONO. Each pass applies the same two blocks of the given neural operator, and the projection gives an intermediate prediction. The checker reads this prediction, and the feedback map converts the output of the checker into updates to the inputs of the two blocks in the next pass.}
\label{fig:architecture}
\end{figure*}

Prior work addresses this problem by sharing weights across layers~\citep{you2022implicit,marwah2023equilibrium,he2026selfcomposing}. Weight sharing keeps the effective depth of a deep operator with a lower model complexity, so the operator can still represent the iterations of a numerical solver and overfits less. {Yet, a PDE is defined by differential operators, which depend on the direction in which the solution varies around each point~\citep{liuschiaffini2024localized}. A prediction with an inaccurate direction therefore does not satisfy the PDE. However, shared layers do not preserve this direction, because they compose the same integral operator, which integrates over the whole domain.} We prove that, under certain conditions, the angular error in predicting this direction is positively correlated with test error across models. This correlation motivates us to investigate whether restoring the direction of the solution gradient can reduce test error.

We introduce Chain of Neural Operators (\textbf{CONO}), a plug-in method for any neural operator without weight sharing that lets shared layers use their intermediate predictions{ to restore this direction}. CONO applies the same layers of a neural operator for several passes. After each pass, the projection of the operator gives an intermediate prediction. A checker reads this prediction with the local operations of a convolutional neural network (CNN)~\citep{lecun1998gradient}, {which compare each value with its neighbors as a differential operator does,} so the checker captures the {direction of this prediction}. A feedback map converts the output of the checker into updates to the inputs of the next pass, so the next pass {can restore the direction of the solution more accurately}. We train the operator, checker and feedback map end-to-end with the loss on the final prediction and allow one restart with a smaller step size.


We evaluate CONO by plugging it into FNO, F-FNO, Transolver and GNOT. We test these operators on Darcy flow and Poisson's equation for steady-state solutions, on Navier--Stokes and Allen--Cahn for solutions at a final time, and on Burgers and diffusion--reaction for autoregressive rollouts. CONO both improves the direction of their predictions and lowers their test error in 16~of~20 valid comparisons, and it lowers the test error~by~10.0--94.0\% in 18~of~them. An operator with CONO also achieves the lowest error on all of these PDEs. To study how these improvements are related, we vary the checker and observe a positive correlation between angular error and test error, in agreement with our theoretical analysis. We further test the robustness of CONO across neural operators of different depths by comparing FNO with and without CONO at depths from 4 to~24, where CONO remains effective. Each operator with CONO achieves these results with 25--71\% of its original parameters. Overall, CONO applies effectively to different neural operators and lowers their error by improving the direction of their predictions.

\section{Related Work}
\label{sec:related}

\textbf{Neural operators.}
Neural operator research has produced a wide range of architectures for predicting PDE solutions, including methods based on transforms, spatial convolutions, and attention.
Transform-based methods convert features to the Fourier, wavelet, or Laplace domain, apply learned operations there, and transform the results back.
Examples include FNO~\citep{li2021fourier}, F-FNO~\citep{tran2023factorized}, U-NO~\citep{rahman2023uno}, MWT~\citep{gupta2021multiwavelet}, WNO~\citep{tripura2023wavelet}, and the Laplace Neural Operator~\citep{cao2024laplace}.
Convolution-based methods learn kernels that combine features from neighboring points.
Examples include CNO~\citep{raonic2023cno}, MgNO~\citep{he2024mgno}, and local neural operators~\citep{liuschiaffini2024localized}.
Attention-based methods combine information across spatial locations or tokens using weights computed from input features or output query locations.
Examples include Galerkin Transformer~\citep{cao2021galerkin}, LOCA~\citep{kissas2022coupled}, ONO~\citep{xiao2024orthogonal}, GNOT~\citep{hao2023gnot}, OFormer~\citep{li2023transformer}, and Transolver~\citep{wu2024transolver}.
Numerical solvers often supply training solutions for these architectures~\citep{holl2020learning,um2020solver,hu2020difftaichi,deng2026differentiable}.
CONO is a plug-in method that applies to these neural operator architectures.

\textbf{Weight sharing in neural operators.}
Prior work has studied weight sharing across the layers of neural operators.
Weight-sharing methods apply the same integral operator or the same layers at every depth, solve for a fixed point of the shared layers, or increase the number of compositions during training.
Examples include F-FNO~\citep{tran2023factorized}, implicit Fourier neural operators~\citep{you2022implicit}, deep equilibrium neural operators~\citep{marwah2023equilibrium}, self-composing neural operators~\citep{he2026selfcomposing}, and RecurrSim~\citep{majid2026recurrsim}.
Many of these methods are designed for a specific class of PDEs.
Applications include deep equilibrium neural operators for steady-state PDEs, self-composing neural operators for high-frequency and multiscale PDEs, and implicit Fourier neural operators for material modeling.
A PDE is defined by differential operators, which depend on the direction in which the solution varies around each point~\citep{liuschiaffini2024localized}.
Shared layers do not preserve this direction, because they compose the same integral operator, which integrates over the whole domain.
CONO lets shared layers use their intermediate predictions to restore this direction more accurately.

\section{Problem Definition}
\label{sec:problem}
Let $\Omega$ be a bounded domain. A steady-state PDE has the governing equation
\[
 \mathcal F(u;x)=0
 \quad\text{in }\Omega ,
\]
where $u$ is the solution, $x$ is the input and $\mathcal F$ is a partial differential operator. A time-dependent PDE has the governing equation
\[
 \partial_t u=\mathcal F(u;x)
 \quad\text{in }\Omega\times(0,T],
\]
where $t$ is time and $T$ is the final time. The input $x$ is a coefficient, a source term or an initial condition. The solution operator $\mathcal G^\dagger$ maps $x$ to $u$~\citep{li2021fourier}.

A neural operator $\mathcal G_\theta$ with weights $\theta$ approximates $\mathcal G^\dagger$~\citep{kovachki2023neural}:
\[
 \mathcal G_\theta
 =Q_\theta\circ B_{\theta_d}\circ\cdots\circ B_{\theta_1}\circ L_\theta .
\]
The lifting map $L_\theta$ maps $x$ to a hidden representation. Each block $B_{\theta_j}$ is a layer with weights $\theta_j$ that applies an integral operator and a nonlinear activation function. The projection $Q_\theta$ maps the last hidden representation to a prediction of $u$, and the depth $d$ is the number of blocks. Given $N$ pairs $(x_i,u_i)$ computed by a numerical solver, we train the neural operator by
\[
 \min_\theta\;\frac1N\sum_{i=1}^{N}
 \ell\bigl(\mathcal G_\theta(x_i),u_i\bigr),
\]
where $\ell$ is the loss. For a steady-state PDE, the neural operator predicts $u$ from $x$. For a time-dependent PDE, it predicts either the solution at the final time $T$ or the solution at the next time step from the previous time steps. In the latter case, feeding each prediction back into $x$ gives an autoregressive rollout. Given a neural operator of depth $d$, our goal is to reduce its test error at the same depth.

\section{Method}
\label{sec:method}\label{sec:loop}\label{sec:feedback}\label{sec:feedbackmap}

CONO is a plug-in method for any neural operator without weight sharing. Given such a neural operator of depth $d$, CONO applies two of its blocks $B_{\theta_1}$ and $B_{\theta_2}$ for $K=d/2$ passes, with the same weights $\theta_1$ and $\theta_2$ in every pass. The workflow is shown in \cref{fig:architecture} and the algorithm is given in \cref{alg:cono}.

\textbf{Passes.} Each pass applies the two blocks once. Pass $k$ starts from the operator state $z_{k-1}$, the hidden representation that pass $k-1$ returns, with $z_0=0$. As in the given neural operator, the lifting map first maps the input $x$ to a hidden representation, the lifted input $I_k=L_\theta(x,\tau_k)$. The normalized pass index $\tau_k=(k-1)/(K-1)$ tells the lifting map which pass it is in. The two blocks then compute
\begin{align}
 y_k &= B_{\theta_1}(z_{k-1}+I_k+\delta_{k-1,1}),\nonumber\\
 (z_k,c_k) &= B_{\theta_2}(y_k+\delta_{k-1,2}).\label{eq:predict}
\end{align}
Here $y_k$ is the output of the first block. The second block returns the new operator state $z_k$ and the features $c_k$ that the given neural operator passes to its projection. The updates $\delta_{k-1,1}$ and $\delta_{k-1,2}$ come from pass $k-1$ as given in \cref{eq:transition}, and they are zero in the first pass. Pass $k+1$ applies the first block to $z_k$, so the output of the second block must have the shape of the input of the first block.

\textbf{Intermediate prediction.} After the two blocks, the projection maps the features to an intermediate prediction:
$v_k=Q_\theta(c_k)$. The given neural operator applies this projection once after its last block, so every $v_k$ is a prediction of the solution $u$. After the last pass, the final prediction is $\widehat u=D(v_K)$, where $D$ is the denormalization of the given neural operator. In an autoregressive rollout, all $K$ passes predict the solution at the same time step, and only $\widehat u$ enters the input for the next time step.

\textbf{Checker.} A checker then reads the intermediate prediction. The checker $\mathcal C_\phi$ is a CNN with weights $\phi$, and it also reads the input and the features:
\begin{equation}
 (\epsilon_k,h_k)=\mathcal C_\phi(x,v_k,c_k,h_{k-1},\sigma_k).
 \label{eq:checker}
\end{equation}
Its output $\epsilon_k$ has the same shape as the prediction. The checker state $h_k$ holds the hidden features of the checker, which the checker reads again in the next pass, with $h_0=0$. The scale $\sigma_k$ halves at each pass.

\textbf{Feedback map.} Last, a feedback map converts the output of the checker into the two updates for the next pass. The output $\epsilon_k$ has the shape of the prediction, and each update has the shape of the input of a block. The feedback map $\mathcal A_\psi$ with weights $\psi$ computes three terms with the shape of the updates:
\begin{equation}
 (f_k,g_k,m_k)=\mathcal A_\psi(\epsilon_k,h_k,z_k,c_k,I_{k+1},\sigma_k).
 \label{eq:assessment-feedback}
\end{equation}
The term $f_k$ maps the output $\epsilon_k$ of the checker, the checker state $h_k$ and the features $c_k$ to the shape of the updates. The gate $g_k$ controls how much of $f_k$ each block receives. The term $m_k$ is the lifted input $I_{k+1}$ of the next pass multiplied elementwise by a factor computed from $h_k$. The two updates are
\begin{equation}
 \delta_{k,1}=m_k+(1-g_k)\odot f_k,\quad \delta_{k,2}=g_k\odot f_k,\label{eq:transition}
\end{equation}
where $\odot$ is the elementwise product. Pass $k+1$ adds $\delta_{k,1}$ to the input of its first block and $\delta_{k,2}$ to the input of its second block, as in \cref{eq:predict}.

\begin{algorithm}[t]
\caption{Applying CONO to a neural operator.}
\label{alg:cono}
\small
\begin{algorithmic}[1]
\REQUIRE input $x$, lifting map $L_\theta$, blocks $B_{\theta_1}$ and $B_{\theta_2}$, projection $Q_\theta$, denormalization $D$, checker $\mathcal C_\phi$, feedback map $\mathcal A_\psi$, number of passes $K$, step size $\alpha$
\ENSURE final prediction $\widehat u$
\item[\textbf{Restart}] training uses $\alpha=1$ and restarts once with $\alpha=1/K$ if the loss is nonfinite or satisfies \cref{eq:alarm}
\STATE Set the operator state $z_0$, the features $c_0$ and the two updates $\delta_{0,1}$ and $\delta_{0,2}$ to zero
\FOR{pass $k=1,\ldots,K$}
\STATE Lift $x$ with $L_\theta$, which gives the lifted input $I_k$
\STATE Apply $B_{\theta_1}$ and $B_{\theta_2}$ to $z_{k-1}$, $I_k$ and the two updates from pass $k-1$, which gives the operator state $z_k$ and the features $c_k$ with step size $\alpha$ (\cref{eq:relax})
\STATE Project $c_k$ with $Q_\theta$, which gives the intermediate prediction $v_k$
\IF{$k<K$}
\STATE Read $v_k$ with the checker $\mathcal C_\phi$, which gives its output $\epsilon_k$
\STATE Convert $\epsilon_k$ with the feedback map $\mathcal A_\psi$ into the two updates $\delta_{k,1}$ and $\delta_{k,2}$
\ENDIF
\ENDFOR
\STATE \textbf{return} $\widehat u=D(v_K)$
\end{algorithmic}
\end{algorithm}

\textbf{Training.} We train the neural operator, the checker and the feedback map end-to-end with the loss $\ell$ of the given neural operator on the final prediction $\widehat u$. For an autoregressive rollout, we sum the losses over all predicted time steps and backpropagate through the rollout.

\textbf{Restart.}\label{sec:restart} We allow one restart of training with a smaller step size $\alpha\in(0,1]$. With a step size, each pass moves the operator state and the features only part of the way to the output $(\widetilde z_k,\widetilde c_k)$ of the second block:
\begin{equation}
 (z_k,c_k)=(1-\alpha)(z_{k-1},c_{k-1})
              +\alpha(\widetilde z_k,\widetilde c_k),\label{eq:relax}
\end{equation}
with $c_0=0$. \Cref{eq:predict} is the case $\alpha=1$, which we use unless training restarts. Let $\bar\ell$ denote the mean loss on the current batch of $N_{\mathrm b}$ pairs and $\bar\ell_{\max}$ the largest finite mean loss on the previous batches. We restart if the loss or the parameters are nonfinite, or if
\begin{equation}
 N_{\mathrm b}\,\bar\ell > N\,\bar\ell_{\max} ,\label{eq:alarm}
\end{equation}
where $N$ is the number of training pairs. The restart trains again from the same initialization with $\alpha=1/K$.

\begin{table*}[!t]
\caption{Main results at depth 8. The first four rows are neural operators, and the next four are the same operators with CONO, which uses four passes. SC-NO and FNO-DEQ are recurrent neural operators built on FNO. Test relative $L^2$ error (\%) is the mean $\pm$ standard deviation over five seeds. Bold indicates the lowest mean in each column and underline the second lowest. For \emph{diverged}, all five training runs diverged. A superscript gives the number of runs that finished when below five. A dash marks a benchmark without results.}
\label{tab:standard}
\centering\tabstyle\renewcommand{\arraystretch}{1.1}
\begin{tabular*}{\linewidth}{@{\extracolsep{\fill}}lcccccc@{}}
\toprule
 & \multicolumn{2}{c}{Steady state} & \multicolumn{2}{c}{Final time} & \multicolumn{2}{c}{Autoregressive rollout} \\
\cmidrule(lr){2-3}\cmidrule(lr){4-5}\cmidrule(l){6-7}
Model & Darcy & Poisson & Navier--Stokes & Allen--Cahn & Burgers & Diff.--react. \\
\midrule
FNO-8 & $1.417\,{\scriptstyle\pm\,0.054}$ & $1.215\,{\scriptstyle\pm\,0.132}$ & $4.377\,{\scriptstyle\pm\,0.155}$ & $2.111\,{\scriptstyle\pm\,0.283}$ & $\underline{0.732}\,{\scriptstyle\pm\,0.187}$ & $\underline{0.796}\,{\scriptstyle\pm\,0.071}$ \\
F-FNO & $0.672\,{\scriptstyle\pm\,0.012}$ & $\underline{0.632}\,{\scriptstyle\pm\,0.016}$ & $3.273\,{\scriptstyle\pm\,0.041}$ & $\underline{0.923}\,{\scriptstyle\pm\,0.071}$ & diverged & diverged \\
Transolver & $\underline{0.581}\,{\scriptstyle\pm\,0.019}$ & $3.178\,{\scriptstyle\pm\,0.975}$ & $37.730\,{\scriptstyle\pm\,3.469}$ & $20.507\,{\scriptstyle\pm\,27.816}$ & diverged & diverged \\
GNOT & $3.563\,{\scriptstyle\pm\,0.086}$ & $9.167\,{\scriptstyle\pm\,1.390}$ & $63.047\,{\scriptstyle\pm\,1.600}$ & $60.775\,{\scriptstyle\pm\,4.570}$ & $630.959\,{\scriptstyle\pm\,759.223}$ & $9.092\,{\scriptstyle\pm\,0.003}$ \\
\midrule
FNO + \textbf{CONO} & $0.993\,{\scriptstyle\pm\,0.030}$ & $0.695\,{\scriptstyle\pm\,0.034}$ & $\underline{2.202}\,{\scriptstyle\pm\,0.245}$ & $1.392\,{\scriptstyle\pm\,0.283}$ & $\mathbf{0.659}\,{\scriptstyle\pm\,0.153}$ & $\mathbf{0.611}\,{\scriptstyle\pm\,0.206}$ \\
F-FNO + \textbf{CONO} & $\mathbf{0.547}\,{\scriptstyle\pm\,0.010}$ & $\mathbf{0.567}\,{\scriptstyle\pm\,0.025}$ & $\mathbf{2.107}\,{\scriptstyle\pm\,0.030}$ & $\mathbf{0.587}\,{\scriptstyle\pm\,0.054}$ & diverged & diverged \\
Transolver + \textbf{CONO} & $0.582\,{\scriptstyle\pm\,0.017}$ & $1.020\,{\scriptstyle\pm\,0.080}$ & $20.453\,{\scriptstyle\pm\,2.007}$ & $3.486\,{\scriptstyle\pm\,0.083}$ & $83.406\,{\scriptstyle\pm\,93.779}$ & $147.527\,{\scriptstyle\pm\,199.678}^{(2)}$ \\
GNOT + \textbf{CONO} & $0.930\,{\scriptstyle\pm\,0.044}$ & $1.228\,{\scriptstyle\pm\,0.347}$ & $36.137\,{\scriptstyle\pm\,6.495}$ & $3.659\,{\scriptstyle\pm\,0.028}$ & $1806.011\,{\scriptstyle\pm\,3606.854}^{(4)}$ & $2.510\,{\scriptstyle\pm\,1.798}$ \\
\midrule
SC-NO & $1.235\,{\scriptstyle\pm\,0.049}$ & $1.061\,{\scriptstyle\pm\,0.089}$ & $2.644\,{\scriptstyle\pm\,0.133}$ & $609.606\,{\scriptstyle\pm\,257.023}$ & $0.884\,{\scriptstyle\pm\,0.137}$ & $1.016\,{\scriptstyle\pm\,0.129}$ \\
FNO-DEQ & $0.671\,{\scriptstyle\pm\,0.040}$ & $0.635\,{\scriptstyle\pm\,0.097}$ & $7.846\,{\scriptstyle\pm\,0.656}$ & $10.208\,{\scriptstyle\pm\,5.058}$ & --- & --- \\
\bottomrule
\end{tabular*}

\end{table*}

\section{Theoretical Analysis}
\label{sec:theory}

\newcommand{\directionTheoremTitle}{Checker and gradient direction}
\textbf{\directionTheoremTitle.}
Under the following assumption, we show that the checker helps estimate the direction of the reference gradient.

\noindent\begin{minipage}{\linewidth}
\begin{assumption}[Signed spatial differences]\label{ass:direction-signal}
Along some spatial direction, the sign of the change in the intermediate prediction correlates with a component of the error in the best affine estimate from the block input alone. Changes up to a chosen magnitude count as zero.
\end{assumption}
\end{minipage}\par

\newcommand{\directionStatement}{%
The checker provides feedback that improves the best affine estimate of the reference gradient direction. Under Assumption~\ref{ass:direction-signal}, the mean squared error is strictly lower than with the block input alone for almost all checker and feedback weights.%
}
\begin{theorem}[\directionTheoremTitle]\label{thm:direction}
\directionStatement
\end{theorem}

\Cref{app:direction-proof} gives the definitions, formal assumption and proof.

\textbf{Gradient angle and test error.}
Under the following three assumptions, we show that the angle between predicted and reference gradients is positively correlated with test error across models.

\noindent\begin{minipage}{\linewidth}
\begin{assumption}[Solution map]\label{ass:solution}
The map from the PDE residual to the solution is differentiable at zero.
\end{assumption}
\begin{assumption}[Small residuals]\label{ass:scale}
The PDE residuals are sufficiently small.
\end{assumption}
\begin{assumption}[Error sizes and spatial patterns]\label{ass:pairing}
Differences in the spatial patterns of the errors do not cancel the positive correlation due to differences in error size.
\end{assumption}
\end{minipage}\par

\newcommand{\angleErrorStatement}{%
Under Assumptions~\ref{ass:solution}--\ref{ass:pairing}, gradient angle and test error have strictly positive Pearson correlation across models for every pairing of error sizes and spatial patterns.%
}
\begin{theorem}[Gradient angle and test error]\label{thm:angle-error}
\angleErrorStatement
\end{theorem}

\Cref{app:error-proof} gives the definitions, formal assumptions and proof.

\section{Experimental Setup}
\label{sec:setup}

\begin{figure*}[!t]
\centering
\includegraphics[width=\textwidth]{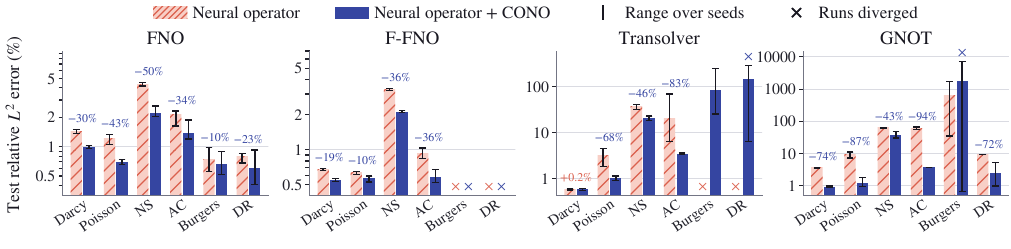}
\caption{Each neural operator at depth 8 and the same operator with CONO. Bars show the mean test error over the runs that finished, and labels give the change in the mean error. A cross marks runs that diverged. NS, AC and DR denote Navier--Stokes, Allen--Cahn and diffusion--reaction.}
\label{fig:pairs}
\end{figure*}

\begin{figure*}[!t]
\centering
\includegraphics[width=\textwidth]{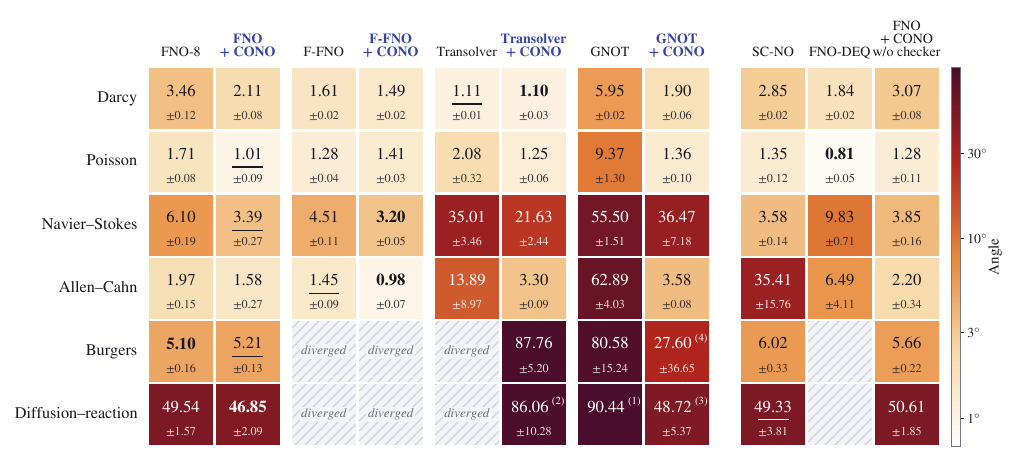}
\caption{Angle between the gradients of the prediction and the reference on the six benchmarks, as the mean $\pm$ standard deviation. Bold indicates the smallest mean on each benchmark and underline the second smallest, among the cells with five runs. A superscript gives the number of runs with an angle when below five.}
\label{fig:angles}
\end{figure*}

\paragraph{Benchmarks.}
We use six benchmarks. Darcy flow~\citep{li2021fourier} and Poisson's equation~\citep{eshaghi2025vino} are steady-state PDEs. On Navier--Stokes~\citep{kossaifi2024multigrid} and Allen--Cahn~\citep{raonic2023cno}, we predict the solution at a final time. On Burgers and diffusion--reaction from PDEBench~\citep{takamoto2022pdebench}, we predict autoregressive rollouts of 31 and 96 time steps. \Cref{app:data} gives the equations and data splits.

\begin{figure*}[!t]
\centering
\includegraphics[width=\textwidth]{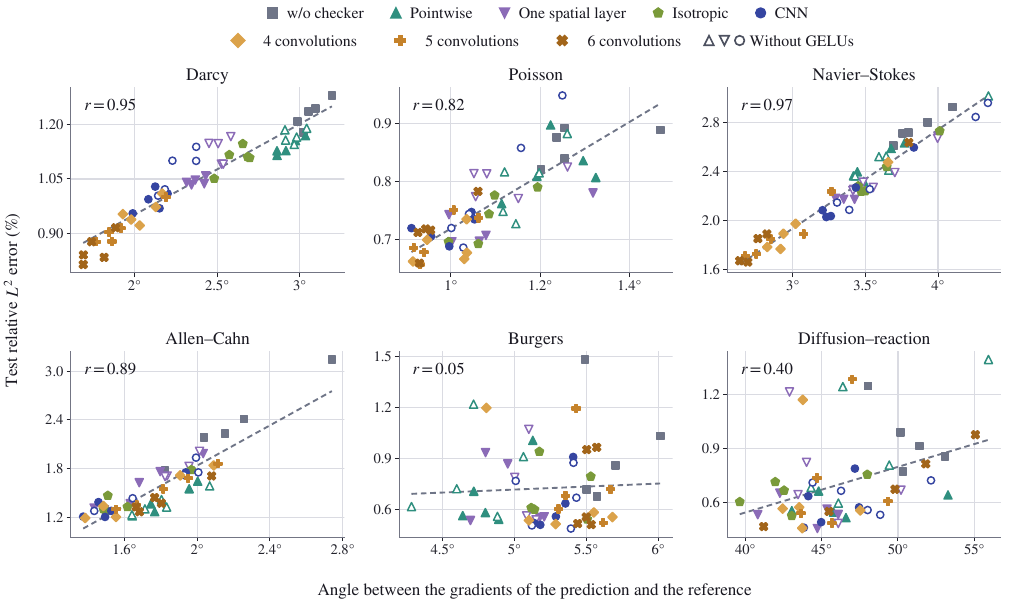}
\caption{Test error against the angle between the gradients of the prediction and the reference for FNO~+~CONO with four passes, without the checker and with variants of its local layers. The dashed line is the least-squares fit, and $r$ is the Pearson correlation over the runs.}
\label{fig:convolutions}
\end{figure*}

\paragraph{Models.}
We apply CONO to four neural operators: the FNO of NeuralOperator~\citep{duruisseaux2026fno}, F-FNO~\citep{tran2023factorized}, Transolver~\citep{wu2024transolver} and GNOT~\citep{hao2023gnot}. We compare with two recurrent neural operators, SC-NO~\citep{he2026selfcomposing} and FNO-DEQ~\citep{marwah2023equilibrium}.

\paragraph{Checker and feedback map.}
The checker has three convolutions with kernels of size three along each spatial axis. A Gaussian error linear unit (GELU) follows each of the first two convolutions, and efficient attention~\citep{shen2021efficient} precedes the third. The scale is $\sigma_k=0.2\cdot 2^{1-k}$. \Cref{app:model} gives the checker and the feedback map in full.

\paragraph{Training and evaluation.}
We use the relative $L^2$ error as the metric:
\begin{equation}
 \ell(\widehat u,u)=
 \frac{\|\widehat u-u\|_2}{\max(\|u\|_2,10^{-12})}.
 \label{eq:objective}
\end{equation}
We train for 1,000 epochs on Poisson and Allen--Cahn and 500 epochs on the other benchmarks (\cref{app:metrics}). We report the test error as the mean and standard deviation over five seeds. For autoregressive rollouts, we compute the error over the full rollout.

\paragraph{Direction of the predictions.}
Let $\widehat u$ be the prediction of a model and $u$ the reference solution of the numerical solver for the same input. At a point $s$ of the domain $\Omega$, the spatial gradient $\nabla u(s)$ points in the direction in which $u$ increases fastest. We measure how closely the gradients of $\widehat u$ follow those of $u$ by the angle
\begin{equation}
 \angle(\widehat u,u)=\arccos
 \frac{\sum_{s}\nabla\widehat u(s)\cdot\nabla u(s)}
      {\sum_{s}\|\nabla\widehat u(s)\|_2\,\|\nabla u(s)\|_2},
 \label{eq:angle}
\end{equation}
where the sums are over the points $s$ of the grid on which $u$ is given. The angle is $0^\circ$ when $\nabla\widehat u(s)$ and $\nabla u(s)$ point in the same direction at every point. For an autoregressive rollout, we average the ratio over the time steps. 

\section{Experiments}
\label{sec:experiments}

We first apply CONO to four neural operators on steady-state solutions, solutions at a final time and autoregressive rollouts (\cref{sec:depth}). We then analyze the direction of the predictions, the depth and the restart (\cref{sec:detail}). We finally compare the cost (\cref{sec:cost}).

\begin{figure*}[!t]
\centering
\includegraphics[width=\textwidth]{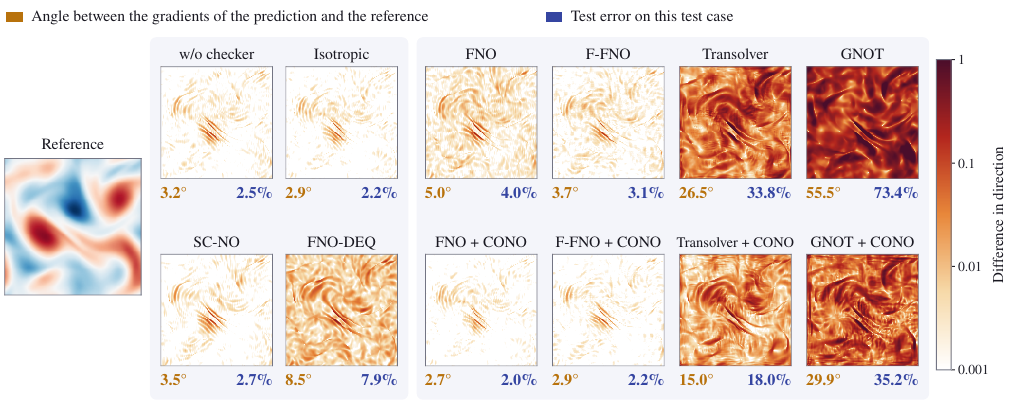}
\caption{Direction and test error of the predictions on one Navier--Stokes test case.}
\label{fig:detail}
\end{figure*}

\begin{figure*}[!t]
\centering
\includegraphics[width=\textwidth]{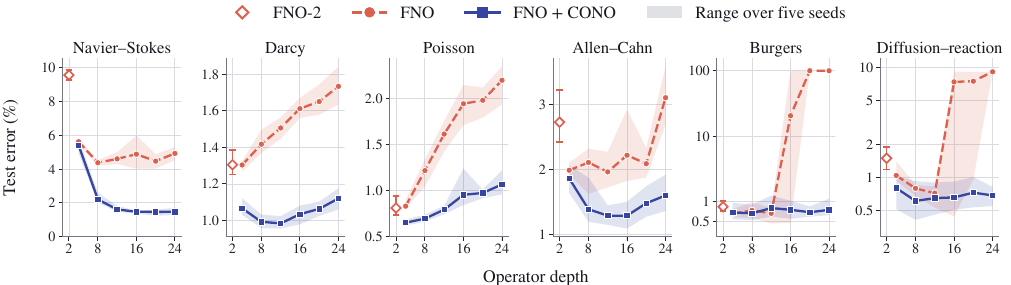}
\caption{Test error against operator depth. We train each model separately at each depth. Markers show the mean over five seeds. The bars for FNO-2 and the shaded regions show the range. Burgers and diffusion--reaction use logarithmic vertical axes.}
\label{fig:depth}
\end{figure*}

\begin{figure}[!t]
\centering
\includegraphics[width=\columnwidth]{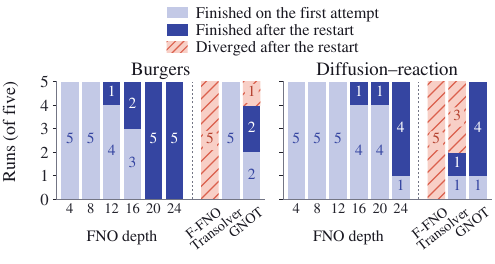}
\caption{Training runs with CONO on Burgers and diffusion--reaction, with five seeds per bar. The first six bars are FNO~+~CONO at each depth, and the last three are the other operators with CONO at depth 8.}
\label{fig:restarts}
\end{figure}

\subsection{Main Results}
\label{sec:depth}

We compare FNO, F-FNO, Transolver and GNOT with and without CONO on each of the six benchmarks (\cref{fig:pairs}). F-FNO and Transolver diverge on Burgers and diffusion--reaction, which leaves 20 comparisons. The mean test error is lower with CONO in 18 of these 20 comparisons. The error of FNO decreases by 10.0--49.7\% on all six benchmarks. The error of F-FNO decreases by 10.3--36.4\% on Darcy, Poisson, Navier--Stokes and Allen--Cahn. The error of Transolver decreases by 45.8--83.0\% on Poisson, Navier--Stokes and Allen--Cahn. The error of GNOT decreases by 42.7--94.0\% on every benchmark except Burgers. On Darcy, Transolver and Transolver~+~CONO achieve similar errors of 0.581\% and 0.582\%. The one exception is GNOT on Burgers, where both errors are above 600\%. Overall, CONO as a plug-in lowers the error of all four neural operators, by 10.0--94.0\% in the 18 comparisons.

\begin{figure*}[!t]
\centering
\includegraphics[width=\textwidth]{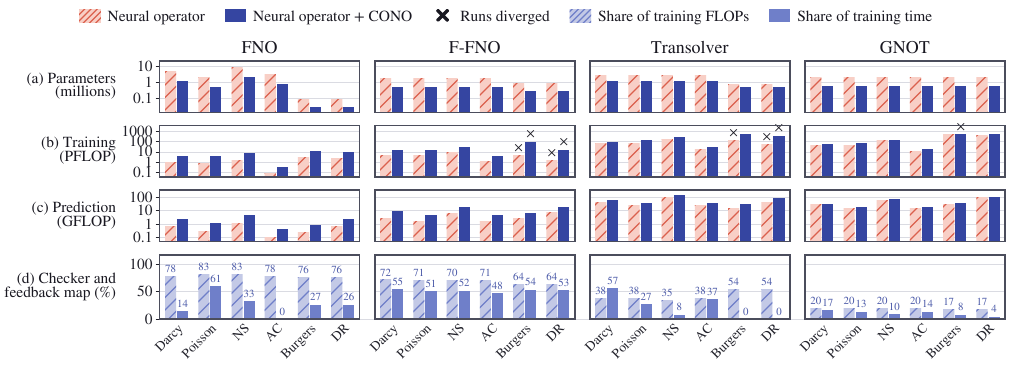}
\caption{Parameters and FLOPs of each neural operator in \cref{tab:standard} and the same operator with CONO. PFLOP and GFLOP denote $10^{15}$ and $10^{9}$ FLOPs. Training FLOPs are those of one training run as the mean over five seeds, and prediction FLOPs are those of one prediction. (d) gives the share of the checker and the feedback map in the training FLOPs and the training time of each operator with CONO.}
\label{fig:cost}
\end{figure*}

We then compare the four operators with CONO against the same operators without CONO and the recurrent neural operators SC-NO and FNO-DEQ in \cref{tab:standard}. For steady-state solutions, F-FNO~+~CONO achieves the lowest error, with 0.547\% on Darcy and 0.567\% on Poisson. Without CONO, the lowest errors are 0.581\% for Transolver and 0.632\% for F-FNO. For solutions at a final time, F-FNO~+~CONO also achieves the lowest error, with 2.107\% on Navier--Stokes and 0.587\% on Allen--Cahn. Without CONO, the lowest errors are 2.644\% for SC-NO and 0.923\% for F-FNO. For autoregressive rollouts, FNO~+~CONO achieves the lowest error, with 0.659\% on Burgers and 0.611\% on diffusion--reaction. Without CONO, the lowest errors are 0.732\% and 0.796\% for FNO. Overall, existing neural operators with CONO achieve the lowest error on all six benchmarks.

\subsection{Component Analysis}
\label{sec:detail}
\label{sec:ablation}
\label{sec:robustness}

We study gradient direction, compare CONO with FNO across depths and examine how often a restart recovers a training run.

\paragraph{Direction.}\label{sec:cnn}
We compare FNO, F-FNO, Transolver and GNOT with and without CONO on the angle in \cref{eq:angle} (\cref{fig:angles}) and on the test error (\cref{tab:standard}). We observe that CONO lowers both the angle and the test error of the four neural operators in 16 of the 20 valid comparisons on the six benchmarks. The four exceptions are that CONO lowers the test error with a larger angle for F-FNO on Poisson and FNO on Burgers; lowers the angle with a similar test error for Transolver on Darcy; and lowers the angle with a higher test error for GNOT on Burgers. {The lower angle agrees with \cref{thm:direction}.}

To further investigate the relationship between the direction and the test error, we change the convolutions, the kernels and the nonlinearity of the checker of FNO~+~CONO to test their effect on the direction (\cref{fig:convolutions}). We measure the angle of the final prediction. We replace the convolutions with pointwise layers to remove the neighboring values, the kernels with isotropic kernels~\citep{dehaan2021gauge} to remove the distinction between directions and the GELUs with the identity to remove the nonlinearity. We observe a positive correlation between the angle and the test error on Darcy, Poisson, Navier--Stokes and Allen--Cahn {in agreement with \cref{thm:angle-error}}. \cref{fig:detail} shows one Navier--Stokes test case. Each change increases the angle together with the error, and the variants without the checker and with more convolutions follow the same trend. This correlation is weaker on Burgers and diffusion--reaction, which are autoregressive rollouts where the error accumulates over the time steps.

\paragraph{Depth.}
We then compare FNO and FNO~+~CONO at depths from 4 to 24 on each of the six benchmarks (\cref{fig:depth}). We observe that FNO~+~CONO achieves a lower test error than FNO at every depth, except on Burgers at depths 4 and 12. As the depth increases, the error of FNO increases sharply on Burgers and diffusion--reaction, where the error of FNO~+~CONO stays at a similar level. Overall, CONO could be effectively applied to different depth of operators.

\paragraph{Restart.}
We finally examine the restart of the neural operators with CONO on Burgers and diffusion--reaction (\cref{fig:restarts}). We observe that more training runs diverge as the depth increases. Overall, the restart recovers most of the training runs that diverge.

\subsection{Cost}
\label{sec:cost}

We compare the parameters and the floating-point operations (FLOPs) of FNO, F-FNO, Transolver and GNOT with and without CONO on each of the six benchmarks (\cref{fig:cost}). We observe that each operator with CONO has 25--71\% of its original parameters, with the checker and the feedback map included. The checker and the feedback map take a much smaller share of the training time than of the training FLOPs. The most costly run, GNOT~+~CONO on diffusion--reaction, trains in about 28 hours on one RTX A6000 against about 24 hours for GNOT. Overall, CONO reduces the parameters of all four operators, and the FLOPs it adds take a smaller share of the training time.

\section{Conclusion}
\label{sec:conclusion}
CONO is a plug-in method for any neural operator without weight sharing. It applies the same blocks for several passes, and a checker with a feedback map lets each pass restore the direction of the solution more accurately. CONO lowers the test error of four neural operators by 10.0--94.0\%, and an operator with CONO achieves the lowest error on all six benchmarks. We observe a positive correlation between the test error and the angle between the gradients of the prediction and the reference, in agreement with our theoretical analysis. This observation is further confirmed by ablating the checker to validate the effect of its convolutions, kernels and nonlinearity on this angle along with the test error. We also show that CONO is robust across neural operators of different depths. Overall, CONO applies effectively to different neural operators and lowers their error by improving the direction of their predictions.
\clearpage
\bibliographystyle{icml2027}
\bibliography{main}
\clearpage
\appendix
\onecolumn
\section{Direction of the Predictions}
\label[appendix]{app:direction}

\subsection{\directionTheoremTitle}
\label[appendix]{app:direction-proof}
\begingroup
\newcommand{\E}{\mathbb E}
\newcommand{\rk}{\operatorname{rank}}
\newcommand{\Corr}{\operatorname{Corr}}
\newcommand{\sd}{\operatorname{sd}}
\newcommand{\gelu}{\operatorname{GELU}}
Fix the joint distribution of the bounded fields entering pass $k$, the checker history, the reference and an interior point $s$ on a finite grid. Write $\E$ for expectation under this distribution. For the scalar prediction channel $v$, let $s_j^\pm$ be opposite neighbors along axis $j$ with fixed separation $\Delta_j$. In $p$ dimensions, define the centered differences $d\in\mathbb R^p$ and unit gradient $U$ by
\[
 d_j=\frac{v(s_j^+)-v(s_j^-)}{\Delta_j},\qquad U=d/\|d\|_2 \text{ for }d\ne0,\qquad U=0 \text{ otherwise}.
\]
In \cref{thm:direction}, the target $T$ is the unit gradient of the reference solution, computed by the same rule as $U$. At $s$, let $B=z_k+I_{k+1}$ be the input to the first block of the next pass before feedback and $Y=B+\delta_{k,1}$ the input after feedback. We fit two affine maps to $T$ by least squares. The first uses $B$ alone. The second uses both $B$ and the feedback update $\delta_{k,1}$.

In each convolution kernel of the checker's first layer, we swap the weights on $s_j^+$ and $s_j^-$ along every axis $j$. We swap only the weights for the prediction channel. The coefficient of $d_j$ changes sign, and the coefficient of $v(s_j^+)+v(s_j^-)$ stays the same. Let $Y^-$ be the resulting input to the next pass.

Let $P_Z$ project each channel onto the span $Z$ of $1$ and the channels of $B$ under the inner product $\langle f,g\rangle=\E[fg]$. Thus $P_ZT$ is the best affine fit to $T$ from $B$ in mean squared error. The residual $R=T-P_ZT$ has mean zero. Its cross-covariance with a feature vector $X$ is $\E[RX^\top]$. Define
\[
 \mathcal D=\operatorname{span}\{\E[R f(d)] : f\text{ is bounded and measurable},\ f(-d)=-f(d)\},\qquad q=\dim\mathcal D .
\]
For a unit vector $a$ and $t\ge0$, let $D_a(t)=\E[R(\mathbf 1_{\{a^\top d>t\}}-\mathbf 1_{\{a^\top d<-t\}})]$, where $\mathbf 1$ denotes an indicator.

\noindent\textbf{Assumption~\ref{ass:direction-signal}} (Signed spatial differences). \textit{There exist a unit vector $a$ and $t\ge0$ with $D_a(t)\ne0$.}

For $x_+=\max(x,0)$, define $s_{a,t}(d)=(a^\top d-t)_+$ and $\psi_{a,t}(d)=s_{a,t}(d)-s_{a,t}(-d)$.
\begin{directionlemma}[Signed differences in a convolution]
The vectors $\E[R\psi_{a,t}(d)]$ span $\mathcal D$. Assumption~\ref{ass:direction-signal} holds exactly when $q>0$.
\end{directionlemma}
\begin{proof}
Each $\psi_{a,t}$ agrees on the bounded support of $d$ with a bounded odd function. Suppose $b$ is orthogonal to all the stated vectors and write $w=b^\top R$. At $t=0$, $\E[w\,a^\top d]=0$. For odd integers $j\ge3$, integration gives
\[
 (a^\top d)^j=j(j-1)\int_0^\infty t^{j-2}\psi_{a,t}(d)\,dt .
\]
Since $d$ is bounded, averaging gives $\E[w(a^\top d)^j]=0$. By homogeneity this holds for all $a\in\mathbb R^p$. Comparing coefficients gives $\E[w f(d)]=0$ for all odd polynomials $f$. Polynomial approximation on a symmetric compact box and taking odd parts extend this identity to continuous odd functions. Thus the finite signed measure $\mu(S)=\E[w\,\mathbf 1_{\{d\in S\}}]$ agrees with its reflection on continuous functions, hence on Borel sets. This proves the identity for all bounded measurable odd $f$, so the two spans have the same orthogonal complement.

The indicator difference is odd, so $D_a(t)\in\mathcal D$. Conversely, $\E[R\psi_{a,t}(d)]=\int_t^\infty D_a(u)\,du$. If all $D_a(t)$ vanish, the span is zero.
\end{proof}

\textbf{Gradient direction of the intermediate prediction.}
The same proof applies when the target is the unit gradient of the intermediate prediction itself, $T=U$. In this case, Assumption~\ref{ass:direction-signal} holds whenever the first fit has nonzero mean squared error. Each component of $U$ is a bounded odd function of $d$. Orthogonality gives $\E[RU^\top]=\E[RR^\top]$, so $\mathcal D$ contains the column space of $\E[RR^\top]$. Every vector $b$ in its null space satisfies $b^\top R=0$ almost surely and is therefore orthogonal to $\mathcal D$. Thus $q=\rk\E[RR^\top]$, which is positive exactly when $\E\|R\|_2^2>0$.

\clearpage
\begin{directionrestatement}[\directionTheoremTitle]
\directionStatement
\end{directionrestatement}
\begin{proof}
We want to show that the checker improves the affine estimate of the gradient direction. We first choose convolution kernels in the checker's first layer to compare predictions at opposite neighbors. The resulting responses correlate with the residual of the original fit. We then trace these responses through the checker and feedback map. Finally, we show that for almost all weights, the update helps predict the residual and thus lowers the mean squared error.

Let $n$ be the minimum width of the two hidden layers and the first feedback update. The lemma and Assumption~\ref{ass:direction-signal} give $r=\min(n,q)\ge1$. For $X=Y$ and $X=Y-Y^-$, we prove $\rk\E[RX^\top]\ge r$ for almost all weights. The first bound gives $\E[RY^\top]\ne0$. The second shows that swapping the weights on opposite neighbors changes this matrix.

\textbf{Step 1. We choose the convolution kernels in the checker's first layer.}
For $X=Y-Y^-$, choose $r$ independent vectors $\E[R\psi_{a,t}(d)]$ from the lemma. For $X=Y$, choose $r$ independent vectors $\E[R s_{a,t}(d)]$, which is possible since $\psi_{a,t}=s_{a,t}-s_{-a,t}$. Select $r$ rows on which the determinant is nonzero.

We use one convolution kernel for each selected vector. For $\lambda>0$, we assign weights $b_j\pm\lambda a_j/\Delta_j$ to $s_j^\pm$ and subtract $\lambda t$ from the bias. With $c_0$ collecting the unchanged terms, the preactivations before and after the swap are
\[
 c_0+\lambda(a^\top d-t),\qquad c_0+\lambda(-a^\top d-t).
\]
Since $\gelu(x)-x_+$ is bounded, dividing the first activation or the difference of the two activations by $\lambda$ gives uniform convergence to $s_{a,t}(d)$ or $\psi_{a,t}(d)$ as $\lambda\to\infty$. The selected determinant of cross-covariances with $R$ is therefore nonzero at finite weights.

\textbf{Step 2. We follow these responses through the checker.}
Vary the center weight from each selected channel to a distinct second-layer channel. The determinant before activation is polynomial in these weights. The coefficient of their product is the nonzero determinant from Step~1. Choose weights where this polynomial is nonzero. As the second-layer biases tend to $+\infty$, the determinant after GELU tends to the same value since $\E R=0$ and $\gelu(x)-x\to0$ as $x\to+\infty$.

Let $H$ be the second GELU output and $c$ the attention features before the output projection. By \cref{eq:global}, $h=H+W_{\rm out}c$ is the checker state. Since $c$ is independent of $W_{\rm out}$, the determinant for $h$ is polynomial in $W_{\rm out}$ with the nonzero determinant for $H$ as its constant term.

\textbf{Step 3. We trace the signal into the next pass.}
Write $M$ for the matrix of $M_\psi$, $F$ for the other terms in $f_k$ and $L$ for the gate input before the bias $\beta$. By \cref{eq:transition,eq:additive,eq:route},
\[
 Y=B+m_k+(1-g_k)\odot(F-\sigma_k M h),\qquad g_k=\tanh(L+\beta).
\]
Within the pass $m_k,F,L,h$ are independent of $M,\beta$. As the selected gate biases tend to $-\infty$, $1-g_k$ tends to $2$ in both evaluations. The limiting minor is polynomial in $M$. The coefficient of the product of the $r$ entries mapping the selected state channels to distinct update channels in order is $(-2\sigma_k)^r$ times the state determinant. Since $\sigma_k>0$, this gives a nonzero minor at finite parameters.

\textbf{Step 4. We prove the rank bound for almost all weights.}
The checker and feedback map are real analytic in their weights. On bounded inputs, the positive normalization stabilizer and compactness of the input closure give a common complex neighborhood of each real parameter vector where denominators stay nonzero. Averaging the power series term by term on a smaller neighborhood shows that each minor is real analytic. A nontrivial real analytic function has a Lebesgue-null zero set, by induction on dimension and Fubini's theorem applied to one-dimensional slices. The two minors are nonzero outside the union of their zero sets.

Since $R$ is orthogonal to $B$, $\E[R\delta_{k,1}^\top]=\E[RY^\top]\ne0$. Projecting onto the enlarged span therefore strictly reduces the mean squared error.
\end{proof}

\begin{directioncorollary}[Restoration by a linear readout]
For $X=Y$ or $X=Y-Y^-$, let $V=X-P_ZX$ and let $P_V$ project onto the span of its channels. Set $C=P_V R$. For any $a$ with $a^\top\E[RX^\top]\ne0$, $a^\top C$ is positively correlated with $a^\top T$.
\end{directioncorollary}
\begin{proof}
Adding $X$ to the fit gives $P_ZT+C$ and reduces the mean squared error by $\E\|C\|_2^2$. Since $\E[RV^\top]=\E[RX^\top]$, the condition gives $\E[(a^\top C)^2]>0$. Orthogonality gives $\E[CT^\top]=\E[CC^\top]$. Since $\E C=0$, the Pearson correlation is $\Corr(a^\top C,a^\top T)=\sd(a^\top C)/\sd(a^\top T)>0$, where $\sd$ denotes standard deviation.
\end{proof}
\endgroup
\clearpage

\subsection{Gradient Angle and Test Error}
\label[appendix]{app:error-proof}
\begingroup
\newcommand{\Cov}{\operatorname{Cov}}
\newcommand{\av}{\operatorname{avg}}
\newcommand{\PDE}{\mathcal P}
\newcommand{\repeatAngleAssumption}[3]{%
\par\noindent\textbf{Assumption~\ref{#1}} (#2). \textit{#3}\par}
Fix a finite test set, a finite number of frames and a finite grid. Let $\PDE$ denote the discrete PDE operator including the initial and boundary conditions. Fix a norm $\|\cdot\|_{\rm r}$ on residuals. The solution map $S$ satisfies $\PDE(S(r))=r$ near zero, and $u=S(0)$ is the reference solution. For a prediction $v$, set $E(v)=N(v-u)$ for any norm $N$. In each frame, let $g=Gv$ and $h=Gu$ for a linear spatial difference $G$. With $s$ indexing grid points and $|\cdot|$ denoting Euclidean length, define
\[
 C=\frac{\sum_s g_s\cdot h_s}{\sum_s |g_s||h_s|},\qquad
 A(v)=\operatorname{avg}_x\arccos(\operatorname{avg}_k C).
\]
Here $k$ indexes frames and $x$ indexes inputs. We assume positive denominators and measure angles in radians.

For a spatial error pattern $p$, only the component of $Gp$ perpendicular to $h$ contributes to the angle to first order. Let~$P_s$ project orthogonally onto the subspace perpendicular to $h_s$, with $P_s=0$ when $h_s=0$. Define
\[
 H(p)=\operatorname{avg}_x\left(\operatorname{avg}_k
 \frac{\sum_s |P_s(Gp)_s|^2}{\sum_s |h_s|^2}\right)^{1/2}.
\]
Let $T$ map PDE residuals linearly to changes in the solution. For $m\ge2$ models with fixed residuals $r_i$, write the linearized error as $Tr_i=b_i p_i$, with size $b_i=N(Tr_i)>0$ and spatial pattern $p_i$. Set $q_i=r_i/b_i$, so $Tq_i=p_i$. For $\varepsilon>0$ and a permutation $\pi$, pair size $b_i$ with pattern $p_{\pi(i)}$ by setting $r_i^\pi(\varepsilon)=\varepsilon b_i q_{\pi(i)}$ and $v_i^\pi(\varepsilon)=S(r_i^\pi(\varepsilon))$.
Let $\bar b$ be the mean size. Sort $d_i=b_i(b_i-\bar b)$ in increasing order $d_{(i)}$ and $H(p_i)$ in decreasing order $H_{[i]}$.
\repeatAngleAssumption{ass:solution}{Solution map}{%
$S$ is differentiable at zero residual with derivative $T=DS(0)$.}
\repeatAngleAssumption{ass:scale}{Small residuals}{%
For every model $i$ and pairing $\pi$, the PDE residual satisfies $\|r_i^\pi(\varepsilon)\|_{\rm r}<\delta$, where $\delta>0$ is the common bound derived in the proof for the fixed residuals $r_1,\ldots,r_m$.}
\repeatAngleAssumption{ass:pairing}{Error sizes and spatial patterns}{%
The spatial patterns of the errors do not cancel the contribution from differences in error size. For the least favorable pairing, $\Gamma=\frac1m\sum_{i=1}^m d_{(i)}H_{[i]}>0$.}%

\textbf{Discussion of the assumptions.}
Assumption~\ref{ass:solution} holds for almost every right-hand side whenever the solution map is locally Lipschitz. This result applies to smooth and nonsmooth PDEs alike. Even a solution with sharp spatial changes can respond smoothly to small changes in the residual.

Assumption~\ref{ass:scale} holds for all sufficiently accurate predictions with the given error patterns. As the predictions approach the reference solution, even the largest residual across all pairings tends to zero.

Assumption~\ref{ass:pairing} holds over a range of error sizes for almost every combination of spatial error patterns in two or more dimensions. With centered differences, the gradient of almost every pattern has a component perpendicular to the reference gradient. As the largest error increases with the others fixed, its positive contribution to the sum grows quadratically, while the negative terms grow only linearly. Among highly accurate models, even small differences in error size suffice when the patterns change the gradient angle by nearly the same amount per unit error.

\begin{anglelemma}[Change in the gradient angle]
As $t\downarrow0$, if $v(t)=u+tp+o(t)$ for fixed $p$, then $A(v(t))=tH(p)+o(t)$.
\end{anglelemma}
\begin{proof}
In one frame, write $z=G(v(t)-u)$, so $g=h+z$ and $z=tGp+o(t)$. At a grid point with $h_s\ne0$, let $n_s=h_s/|h_s|$. Decomposing $z_s$ into its components parallel and perpendicular to $h_s$ gives
\[
 |g_s||h_s|-g_s\cdot h_s
 =|h_s|\bigl(|h_s+z_s|-|h_s|-n_s\cdot z_s\bigr)
 =\frac{|h_s|\,|P_s z_s|^2}{|h_s+z_s|+|h_s|+n_s\cdot z_s}.
\]
The denominator is $2|h_s|+O(t)$. Points with $h_s=0$ contribute zero. Since $\sum_s |g_s||h_s|=\sum_s |h_s|^2+O(t)$, we obtain
\[
 2(1-C)=t^2\frac{\sum_s |P_s(Gp)_s|^2}{\sum_s |h_s|^2}+o(t^2).
\]
For each input $x$, let $\theta_x=\arccos(\av_k C)$. Averaging over frames and taking square roots gives
\[
 2\sin(\theta_x/2)
 =t\left(\av_k\frac{\sum_s |P_s(Gp)_s|^2}{\sum_s |h_s|^2}\right)^{1/2}+o(t).
\]
It follows that $\theta_x=O(t)$. Using $2\sin(\theta_x/2)=\theta_x+O(\theta_x^3)$ and averaging over inputs gives $A(v(t))=tH(p)+o(t)$.
\end{proof}

\clearpage
\begin{errorrestatement}
\angleErrorStatement
\end{errorrestatement}
\begin{proof}
We want to show that the gradient angle and test error are positively correlated across models. We first fix the spatial pattern of the error and derive how the angle changes with the test error. We then allow the pattern to vary across models and compute the covariance between the angle and the test error. Finally, we show that the covariance remains positive even for the least favorable pairing of error sizes and spatial patterns.

\textbf{Step 1. We express the gradient angle in terms of the test error.}
Fix a pairing $\pi$ and write $v_i=v_i^\pi(\varepsilon)$. Model $i$ has PDE residual $\PDE(v_i)=\varepsilon b_i q_{\pi(i)}$. By Assumption~\ref{ass:solution}, the solution map $S$ has derivative $T$ at zero. Since $Tq_{\pi(i)}=p_{\pi(i)}$, we have
\[
 v_i=S(\varepsilon b_iq_{\pi(i)})
    =u+\varepsilon b_i p_{\pi(i)}+o(\varepsilon).
\]
The reverse triangle inequality and $N(p_{\pi(i)})=1$ give $E(v_i)=\varepsilon b_i+o(\varepsilon)$. Applying the lemma with $t=\varepsilon b_i$ and $p=p_{\pi(i)}$ gives
\[
 A(v_i)=\varepsilon b_i H(p_{\pi(i)})+o(\varepsilon)
       =H(p_{\pi(i)})E(v_i)+o(\varepsilon).
\]
Thus the spatial pattern determines how much the gradient angle changes per unit of test error.

\textbf{Step 2. We separate the contributions of error size and spatial pattern.}
By Step~1, the mean test error is $\bar E=m^{-1}\sum_i E(v_i)=\varepsilon\bar b+o(\varepsilon)$. Substituting the two expansions into the covariance across models gives
\begin{align*}
 \Cov_i(E(v_i),A(v_i))
 &=\frac1m\sum_{i=1}^m (E(v_i)-\bar E)A(v_i)\\
 &=\frac{\varepsilon^2}{m}\sum_{i=1}^m b_i(b_i-\bar b)H(p_{\pi(i)})+o(\varepsilon^2).
\end{align*}
Let $\bar H$ be the mean of the $H(p_i)$. Since the mean of $d_i=b_i(b_i-\bar b)$ is $\operatorname{Var}_i(b_i)$, the coefficient of $\varepsilon^2$ satisfies
\[
 \frac1m\sum_i d_i H(p_{\pi(i)})
 =\bar H\operatorname{Var}_i(b_i)+\Cov_i\bigl(d_i,H(p_{\pi(i)})\bigr).
\]
The first term comes from differences in error size and is the same for every pairing. The second term depends on which spatial pattern goes with each size.

\textbf{Step 3. We find the least favorable pairing.}
By the rearrangement inequality, the sum in Step~2 is smallest when we pair the $d_i$ in increasing order with the $H(p_j)$ in decreasing order. The resulting coefficient is $\Gamma$ in Assumption~\ref{ass:pairing}. Since there are finitely many permutations, the remainder is uniform in $\pi$. Hence
\[
 \min_\pi\Cov_i(E(v_i^\pi(\varepsilon)),A(v_i^\pi(\varepsilon)))
 =\varepsilon^2\Gamma+o(\varepsilon^2).
\]

\textbf{Step 4. We prove positive correlation for every pairing.}
By Assumption~\ref{ass:pairing}, $\Gamma>0$. The remainder in Step~3 is $o(\varepsilon^2)$, so we can choose $\varepsilon_0>0$ such that its magnitude is at most $\varepsilon^2\Gamma/2$ whenever $0<\varepsilon<\varepsilon_0$. In this range,
\[
 \min_\pi\Cov_i(E(v_i^\pi(\varepsilon)),A(v_i^\pi(\varepsilon)))
 \ge \frac{\varepsilon^2\Gamma}{2}>0.
\]
To obtain the residual bound in Assumption~\ref{ass:scale}, set
\[
 M=\max_{i,j} b_i\|q_j\|_{\rm r},\qquad \delta=\varepsilon_0 M .
\]
Each pair $(i,j)$ occurs in some permutation, so $\max_{i,\pi}\|r_i^\pi(\varepsilon)\|_{\rm r}=\varepsilon M$. Since $Tq_j=p_j\ne0$, we have $M>0$. Assumption~\ref{ass:scale} now gives $\varepsilon M<\delta=\varepsilon_0 M$, hence $\varepsilon<\varepsilon_0$. The positive covariance for each pairing implies that both standard deviations are nonzero. The Pearson correlation is therefore strictly positive for every pairing.
\end{proof}
\endgroup

\clearpage
\section{Training and Evaluation Parameters}
\label[appendix]{app:metrics}
\Cref{tab:settings,tab:params} give the training settings and parameter counts. We use seeds 0, 101, 202, 303 and 404 and the same training examples at all depths. Each model uses the same depth during training and inference, and the width and number of Fourier modes are fixed on each benchmark.

\begin{table}[ht]
\centering
\caption{Training and evaluation parameters of FNO and FNO~+~CONO. For Burgers and diffusion--reaction, examples are trajectories and rollout lengths are in time steps. The initial learning rate is $10^{-3}$ on all six benchmarks.}
\label{tab:settings}
\small\setlength{\tabcolsep}{2pt}\renewcommand{\arraystretch}{1.08}
\begin{tabular*}{\linewidth}{@{\extracolsep{\fill}}lcccccc@{}}
\toprule
 & \multicolumn{4}{c}{Single field} & \multicolumn{2}{c}{Autoregressive rollout}\\
\cmidrule(lr){2-5}\cmidrule(l){6-7}
Parameter & Navier--Stokes & Darcy & Poisson & Allen--Cahn & Burgers & Diff.--react.\\
\midrule
Grid & $128^2$ & $85^2$ & $64^2$ & $64^2$ & 256 & 256\\
Training examples & 1,000 & 1,000 & 1,000 & 256 & 9,000 & 9,000\\
Test examples & 200 & 200 & 100 & 128 & 1,000 & 1,000\\
Input time steps & --- & --- & --- & --- & 10 & 5\\
Training rollout & --- & --- & --- & --- & 31 & 25\\
Test rollout & --- & --- & --- & --- & 31 & 96\\
\midrule
Width & 32 & 32 & 32 & 16 & 20 & 20\\
Batch size & 32 & 20 & 100 & 32 & 50 & 50\\
Epochs & 500 & 500 & 1,000 & 1,000 & 500 & 500\\
Optimizer & AdamW & AdamW & Adam & AdamW & Adam & Adam\\
Weight decay & $10^{-4}$ & $10^{-4}$ & 0 & $10^{-6}$ & $10^{-4}$ & $10^{-4}$\\
Optimizer epsilon & $10^{-6}$ & $10^{-6}$ & $10^{-8}$ & $10^{-8}$ & $10^{-8}$ & $10^{-8}$\\
Schedule & Cosine & Step & Plateau & Exponential & Step & Step\\
\bottomrule
\end{tabular*}
\end{table}

\paragraph{Optimization.}
For Navier--Stokes and Darcy, we use AdamW from NeuralOperator. On Navier--Stokes, we sum the errors within each batch and anneal the learning rate with a cosine schedule over 500 epochs. On Darcy, Burgers and diffusion--reaction, we halve the learning rate every 100 epochs. On Allen--Cahn, we multiply it by 0.98 after each epoch following \citet{raonic2023cno}.

For Poisson, we halve the learning rate after 50 epochs without improvement. For FNO,
we monitor the sum of the batch mean squared errors on the training set~\citep{eshaghi2025vino}. For FNO~+~CONO, we monitor the sum of the batch mean relative $L^2$ errors. All three additional backbones use the mean squared error for scheduling. All models on Poisson minimize the relative $L^2$ error.

\paragraph{Autoregressive rollout.}
We start from the solutions at the input time steps and replace the oldest solution with the new prediction at every time step. We initialize the operator and checker states to zero at each time step. We differentiate through all the time steps of the training rollout. On both the training and test sets, we evaluate \cref{eq:objective} over the full rollout of 31 time steps on Burgers and 96 time steps on diffusion--reaction.

\paragraph{Evaluation.}
For each test example, we compute the relative $L^2$ error in \cref{eq:objective} with the prediction and target in physical units. For autoregressive rollouts, we compute both norms over the full rollout. We average the errors over the test examples for each seed and report the mean and sample standard deviation of these averages over five seeds. We use the unrounded means to compute relative changes in error. We train each FNO~+~CONO model in \cref{fig:depth} on one RTX A6000 and evaluate its last checkpoint. In twelve diffusion--reaction runs, a prediction during the accelerated rollout differed from its PyTorch counterpart by more than $10^{-5}$ in relative $L^2$ norm. We reevaluated these checkpoints in PyTorch on the same data over all 96 time steps. Eleven came from the first attempt and one from a restart.

\clearpage
\paragraph{Parameter counts.}
We count each shared weight once and each complex weight as two real parameters. With $n_{\mathrm{ch}}$ channels, a complex $n_{\mathrm{ch}}\times n_{\mathrm{ch}}$ matrix at one Fourier mode therefore contributes $2n_{\mathrm{ch}}^2$ parameters. We include the lifting and projection maps and, for FNO~+~CONO, the checker and feedback map.

\begin{table}[!ht]
\centering
\caption{Trainable parameters of FNO and FNO~+~CONO in \cref{fig:depth}.}
\label{tab:params}
\tabstyle
\begin{tabular*}{\linewidth}{@{\extracolsep{\fill}}lrrrrrr@{}}
\toprule
Model & Navier--Stokes & Darcy & Poisson & Allen--Cahn & Burgers & Diff.--react. \\
\midrule
FNO-2 & 2,237,057 & 1,188,481 & 535,297 & 823,297 & 25,057 & 24,857 \\
FNO-4 & 4,469,601 & 2,372,449 & 1,063,905 & 1,643,633 & 45,997 & 45,797 \\
FNO-8 & 8,934,689 & 4,740,385 & 2,121,121 & 3,284,305 & 87,877 & 87,677 \\
FNO-12 & 13,399,777 & 7,108,321 & 3,178,337 & 4,924,977 & 129,757 & 129,557 \\
FNO-16 & 17,864,865 & 9,476,257 & 4,235,553 & 6,565,649 & 171,637 & 171,437 \\
FNO-20 & 22,329,953 & 11,844,193 & 5,292,769 & 8,206,321 & 213,517 & 213,317 \\
FNO-24 & 26,795,041 & 14,212,129 & 6,349,985 & 9,846,993 & 255,397 & 255,197 \\
\midrule
FNO + \textbf{CONO} & 2,269,698 & 1,221,122 & 567,938 & 831,938 & 33,218 & 32,718 \\
\bottomrule
\end{tabular*}

\end{table}

\paragraph{FLOPs and training time.}
\Cref{fig:cost}(d) gives the share of the checker and the feedback map in the cost of each operator with CONO. The share is one minus the cost without the checker and the feedback map divided by the cost with them. For FNO on all benchmarks and for the other operators on Darcy, Poisson and Allen--Cahn, the cost without them is that of the same model trained without the checker. On Navier--Stokes, Burgers and diffusion--reaction, the other operators have no such runs. There we use the cost of the original operator, which applies a block the same number of times. We compare the FLOPs per training example and the training time per update. Three shares of the training time are negative, between $-15\%$ and $-2\%$, and we report them as zero. We count FLOPs with the PyTorch FLOP counter and add the FFTs. Training FLOPs include the first attempt of a restarted run.

\section{Benchmarks}
\label[appendix]{app:data}
We describe the inputs and targets of the six benchmarks in \cref{sec:setup}. The first four benchmarks have a single target field. The last two require autoregressive rollouts.

\paragraph{Navier--Stokes.}
The input $x$ is a time-independent force and the target is the vorticity $u(\cdot,5)$~\citep{kossaifi2024multigrid}. The velocity $\mathbf U$ and the vorticity $u=\nabla\times\mathbf U$ satisfy
\begin{equation}
 \partial_t u+\mathbf U\cdot\nabla u=\mathrm{Re}^{-1}\Delta u+x,\qquad
 \nabla\cdot\mathbf U=0,\qquad u(\cdot,0)=0
\end{equation}
on the periodic domain $[0,2\pi)^2$ at $\mathrm{Re}=500$. Following \citet{ijcai2026p535}, we take the first 1,000 training examples and the first 200 examples of the separate test set. We fit Gaussian normalizers to the training inputs and outputs and retain the final incomplete batch. The FNO mode arguments are $(32,32)$.

\paragraph{Darcy.}
The input $x$ is a permeability field and the target is the pressure $u$ on $\Omega=(0,1)^2$~\citep{li2021fourier}, where
\begin{equation}
 -\nabla\cdot(x\nabla u)=1\quad\text{in }\Omega,\qquad u=0\quad\text{on }\partial\Omega .
\end{equation}
Thresholding a Gaussian random field gives a permeability of either 3 or 12 at each point. We take every fifth point of the $421\times421$ grid along both axes, retain the 24 validation examples and use the input and output normalization of the benchmark. We set the FNO mode arguments to $(24,22)$ and the padding fraction to 0.106.

\paragraph{Poisson.}
The input $x$ is a source and the target is the solution $u$ of
\begin{equation}
 -\Delta u=x\quad\text{in }(0,1)^2,\qquad u=0\quad\text{on }\partial(0,1)^2 .
\end{equation}
We use the VINO generator and finite difference solver~\citep{eshaghi2025vino} with seed 42, length scale 0.1 and forcing scale 100. We generate 1,000 training examples followed by 100 independent test examples and reuse these data for all five training seeds. The solution grid has the 64 interior coordinates $1/65,\ldots,64/65$ along each axis. We divide $x$ by 100, append the coordinate features on the inclusive grid $[0,1]^2$ and keep $u$ in physical units. We retain $16\times8$ Fourier coefficients and use no spatial padding.

\paragraph{Allen--Cahn.}
We predict the phase field $u$ at $t=0.0002$ from its initial value $x$. The benchmark of \citet{raonic2023cno} uses
\begin{equation}
 \partial_t u=\Delta u-\lambda^2u(u^2-1),\qquad
 u(\cdot,0)=x,\qquad \lambda=220
\end{equation}
on $[0,1]^2$, where $x$ is a random sine series. We use the published data split, including 128 validation examples, and the min--max normalization of the benchmark. We retain $40\times20$ Fourier coefficients.

\paragraph{Burgers.}
The scalar velocity field $u$ satisfies the viscous Burgers equation~\citep{takamoto2022pdebench}
\begin{equation}
 \partial_t u+\nabla(u^2/2)=(\nu/\pi)\Delta u,\qquad \nu=0.01
\end{equation}
on the periodic unit interval. We take every fifth time step of the data. The ten input time steps cover $t=0,0.05,\ldots,0.45$ and the 31 predicted time steps cover $t=0.5,0.55,\ldots,2$.

\paragraph{Diffusion--reaction.}
The concentration $u$ satisfies
\begin{equation}
 \partial_t u=\nu\Delta u+\rho u(1-u),\qquad \nu=0.5,\quad \rho=1
\end{equation}
on the periodic unit interval. PDEBench~\citep{takamoto2022pdebench} normalizes the initial condition to $[0,1]$. The five input time steps cover $t=0,0.01,\ldots,0.04$. Training ends at $t=0.29$ and evaluation at $t=1$. On both PDEBench tasks we use the first 1,000 trajectories for testing and the remaining 9,000 for training. We take every fourth spatial point, retain the original coordinates and physical units, and use twelve Fourier coefficients and two points of padding. The projection has hidden width 128 on these two tasks, Poisson and Allen--Cahn.

\section{Checker and Feedback Map}
\label[appendix]{app:model}
We give the checker and feedback map of \cref{fig:architecture} for $k<K$. We write the operations on the original grid and restore the spatial padding before adding the two updates to the operator blocks.

\subsection{Checker}
Let $s$ be the root mean square of the training targets in the units of $v_k$. On Allen--Cahn we use the standard deviation about the training mean. The first convolution takes the input fields and coordinates, $v_k/s$, the normalized features $\operatorname{norm}(c_k)$ and a constant channel $\log\sigma_k$. On Navier--Stokes, Poisson and Allen--Cahn, we also center the prediction and standardize the input fields with their training statistics. For a vector $e$ of $n_{\mathrm{ch}}$ channels at a grid point, we use
\begin{equation}
 \operatorname{norm}(e)=e\left(n_{\mathrm{ch}}^{-1}\sum_{r=1}^{n_{\mathrm{ch}}} e_r^2+10^{-6}\right)^{-1/2}.
\end{equation}
Let $P$ be a pointwise linear map. We add $P\operatorname{norm}(h_{k-1})$ to the first convolution before the GELU. All three convolutions use stride one, one point of zero padding, biases and kernels of size three in one dimension and $3\times3$ in two dimensions. The hidden width equals the number of channels in $c_k$.

Let $n_{\mathrm{pt}}$ be the number of grid points and $H\in\mathbb R^{n_{\mathrm{pt}}\times n_{\mathrm{ch}}}$ the features after the second GELU. Let $W_{\mathrm{qry}},W_{\mathrm{key}},W_{\mathrm{val}},W_{\mathrm{out}}$ be the query, key, value and output projection matrices. Following \citet{shen2021efficient}, we compute the queries $E_{\mathrm{qry}}$, keys $E_{\mathrm{key}}$, values $E_{\mathrm{val}}$ and state $h_k$ with softmax over channels for queries and points for keys,
\begin{align}
 E_{\mathrm{qry}}&=\operatorname{softmax}_{\mathrm{ch}}(\operatorname{norm}(H)W_{\mathrm{qry}}^\top),\quad
 E_{\mathrm{key}}=\operatorname{softmax}_{\mathrm{pt}}(\operatorname{norm}(H)W_{\mathrm{key}}^\top),\quad E_{\mathrm{val}}=HW_{\mathrm{val}}^\top,\nonumber\\
 h_k&=H+\bigl[E_{\mathrm{qry}}(E_{\mathrm{key}}^\top E_{\mathrm{val}})\bigr]W_{\mathrm{out}}^\top.\label{eq:global}
\end{align}
Computing $E_{\mathrm{key}}^\top E_{\mathrm{val}}$ first gives an $n_{\mathrm{ch}}\times n_{\mathrm{ch}}$ matrix shared by all points. The last convolution maps $h_k$ to $\epsilon_k$. We retain $h_k$ for both the feedback map and the next pass.

\newpage
\subsection{Convolutions of the Checker}
A spatial convolution can compare each value with its neighbors. A pointwise layer alone receives only the value at the center.

A convolution can distinguish an increase from a decrease along the same axis. For a center value $a$ and a change $b>0$, consider the neighborhoods $(a-b,a,a+b)$ and $(a+b,a,a-b)$ in one channel. Both have the value $a$ at the center. A convolution with coefficients $w_-,w_0,w_+$ gives responses that differ by
\begin{equation}
 2b(w_+-w_-).
 \label{eq:direction}
\end{equation}
This difference is nonzero when $w_+\ne w_-$.

Convolutions with biases compose to an affine map. The response to a fixed perturbation is then independent of the initial field. With a nonlinearity, the same perturbation can elicit different responses in flat regions and near sharp transitions.

In two dimensions, the signed difference in \cref{eq:direction} has a counterpart between the two axes. Consider a $3\times3$ patch whose value is the squared horizontal offset minus the squared vertical offset, and the patch with the opposite sign. Both patches sum to zero at each distance from the center. A kernel with equal weights at equal distances gives the same response to both. Subtracting the sum of the two vertical neighbors from that of the two horizontal neighbors gives $4$ and $-4$, respectively.

\subsection{Feedback Map}
\label[appendix]{app:feedback}
In \cref{eq:assessment-feedback}, let $W_1,\ldots,W_5$ denote learned matrices, $\beta$ the gate bias and $[\,\cdot,\cdot\,]$ concatenation over channels. First, the term $m_k$ is the lifted input $I_{k+1}$ multiplied elementwise by a factor computed from the checker state $h_k$. We add it to the operator state and the lifted input, which gives $q_k$:
\begin{equation}
 m_k=\tanh(W_1 h_k)\odot I_{k+1},\qquad q_k=z_k+I_{k+1}+m_k .
 \label{eq:input}
\end{equation}
We then map $\epsilon_k$ and $h_k$ to the width of the neural operator with $R_\psi$ and $M_\psi$. We also multiply a linear map of $c_k$ elementwise by a factor computed from $h_k$. The resulting term $f_k$ and gate $g_k$ are
\begin{align}
 f_k &= R_\psi(-\sigma_k s\epsilon_k)-\sigma_k M_\psi(h_k)
 +W_2\bigl[\tanh(W_3h_k)\odot W_4c_k\bigr],\label{eq:additive}\\
 g_k &= \tanh\bigl(W_5[q_k,h_k]+\beta\bigr).\label{eq:route}
\end{align}
The second block receives $g_k\odot f_k$ and the first block receives $(1-g_k)\odot f_k$. Only the first block receives $m_k$. On Darcy, we apply the boundary mask to the projected prediction and to the field $-\sigma_k s\epsilon_k$ before applying $R_\psi$. The checker state does not receive this mask.

\paragraph{Initialization.}
We initialize the query, key and value projections and both projections of the context features ($W_4$ and $W_2$) to the identity. The output projection of the attention layer, $P$, $R_\psi$ and $M_\psi$ start at zero. We also set $W_1$, $W_3$, $W_5$, $\beta$ and the weights on the channels carrying $\operatorname{norm}(c_k)$ in the first convolution to zero. Both updates in \cref{eq:transition} are therefore zero at initialization.

\section{Ablations of the Checker}
\label[appendix]{app:cnn}
\paragraph{Checker across neural operators.}
\Cref{tab:checker-transfer} extends the ablation in \cref{fig:convolutions} to all four architectures. The checker lowers test error for every operator and seed on Poisson and Allen--Cahn. On Darcy, it lowers the mean error for FNO, F-FNO and GNOT. Transolver~+~CONO has lower error without the checker. The table also gives the angle between the gradients of the prediction and the reference (\cref{sec:detail}).

\begin{table}[!ht]
\centering
\caption{Test relative $L^2$ error and angle between the gradients of the prediction and the reference with and without the checker for four passes over five seeds. Bold indicates the lower mean in each pair.}
\label{tab:checker-transfer}
\tabstyle
\begin{tabular*}{\linewidth}{@{\extracolsep{\fill}}lcccccc@{}}
\toprule
 & \multicolumn{2}{c}{Darcy} & \multicolumn{2}{c}{Poisson} & \multicolumn{2}{c}{Allen--Cahn} \\
\cmidrule(lr){2-3}\cmidrule(lr){4-5}\cmidrule(l){6-7}
Model & w/o checker & Full & w/o checker & Full & w/o checker & Full \\
\midrule
\multicolumn{7}{@{}l}{Test relative $L^2$ error (\%)} \\
FNO + CONO & $1.228\,{\scriptstyle\pm\,0.038}$ & $\mathbf{0.993}\,{\scriptstyle\pm\,0.030}$ & $0.863\,{\scriptstyle\pm\,0.032}$ & $\mathbf{0.695}\,{\scriptstyle\pm\,0.034}$ & $2.350\,{\scriptstyle\pm\,0.503}$ & $\mathbf{1.392}\,{\scriptstyle\pm\,0.283}$ \\
F-FNO + CONO & $0.647\,{\scriptstyle\pm\,0.005}$ & $\mathbf{0.547}\,{\scriptstyle\pm\,0.010}$ & $0.705\,{\scriptstyle\pm\,0.046}$ & $\mathbf{0.567}\,{\scriptstyle\pm\,0.025}$ & $0.965\,{\scriptstyle\pm\,0.066}$ & $\mathbf{0.587}\,{\scriptstyle\pm\,0.054}$ \\
Transolver + CONO & $\mathbf{0.504}\,{\scriptstyle\pm\,0.013}$ & $0.582\,{\scriptstyle\pm\,0.017}$ & $1.456\,{\scriptstyle\pm\,0.347}$ & $\mathbf{1.020}\,{\scriptstyle\pm\,0.080}$ & $6.441\,{\scriptstyle\pm\,1.796}$ & $\mathbf{3.486}\,{\scriptstyle\pm\,0.083}$ \\
GNOT + CONO & $3.735\,{\scriptstyle\pm\,0.133}$ & $\mathbf{0.930}\,{\scriptstyle\pm\,0.044}$ & $8.130\,{\scriptstyle\pm\,1.787}$ & $\mathbf{1.228}\,{\scriptstyle\pm\,0.347}$ & $66.183\,{\scriptstyle\pm\,8.804}$ & $\mathbf{3.659}\,{\scriptstyle\pm\,0.028}$ \\
\midrule
\multicolumn{7}{@{}l}{Angle between the gradients ($^\circ$)} \\
FNO + CONO & $3.071\,{\scriptstyle\pm\,0.080}$ & $\mathbf{2.114}\,{\scriptstyle\pm\,0.079}$ & $1.284\,{\scriptstyle\pm\,0.106}$ & $\mathbf{1.014}\,{\scriptstyle\pm\,0.090}$ & $2.203\,{\scriptstyle\pm\,0.342}$ & $\mathbf{1.582}\,{\scriptstyle\pm\,0.271}$ \\
F-FNO + CONO & $1.906\,{\scriptstyle\pm\,0.014}$ & $\mathbf{1.490}\,{\scriptstyle\pm\,0.017}$ & $1.701\,{\scriptstyle\pm\,0.036}$ & $\mathbf{1.407}\,{\scriptstyle\pm\,0.026}$ & $1.430\,{\scriptstyle\pm\,0.098}$ & $\mathbf{0.983}\,{\scriptstyle\pm\,0.073}$ \\
Transolver + CONO & $\mathbf{1.038}\,{\scriptstyle\pm\,0.020}$ & $1.098\,{\scriptstyle\pm\,0.027}$ & $1.957\,{\scriptstyle\pm\,0.407}$ & $\mathbf{1.252}\,{\scriptstyle\pm\,0.059}$ & $7.837\,{\scriptstyle\pm\,2.950}$ & $\mathbf{3.295}\,{\scriptstyle\pm\,0.087}$ \\
GNOT + CONO & $6.142\,{\scriptstyle\pm\,0.196}$ & $\mathbf{1.896}\,{\scriptstyle\pm\,0.062}$ & $8.481\,{\scriptstyle\pm\,1.241}$ & $\mathbf{1.356}\,{\scriptstyle\pm\,0.097}$ & $68.124\,{\scriptstyle\pm\,6.949}$ & $\mathbf{3.579}\,{\scriptstyle\pm\,0.077}$ \\
\bottomrule
\end{tabular*}

\end{table}

\newpage
\paragraph{Convolutions in FNO~+~CONO.}
\Cref{tab:checker-all} gives the numerical results of \cref{fig:convolutions} and adds two variants without GELUs. We keep $K=4$ and fix the checker state and attention operation.

\begin{table}[ht]
\centering
\caption{Local layers of the checker. Test relative $L^2$ error (\%) over five seeds, except for $\dagger$ (four seeds). NS, AC and DR denote Navier--Stokes, Allen--Cahn and diffusion--reaction.}
\label{tab:checker-all}
\tabstyle
\footnotesize\begin{tabular*}{\linewidth}{@{\extracolsep{\fill}}lccccccc@{}}
\toprule
Local layers & GELU & NS & Darcy & Poisson & AC & Burgers & DR \\
\midrule
\multirow{2}{*}{Pointwise} & No & $2.567\,{\scriptstyle\pm\,0.260}$ & $1.168\,{\scriptstyle\pm\,0.019}$ & $0.798\,{\scriptstyle\pm\,0.062}$ & $1.373\,{\scriptstyle\pm\,0.137}$ & $0.806\,{\scriptstyle\pm\,0.267}$ & $0.947\,{\scriptstyle\pm\,0.353}$ \\
 & Yes & $2.460\,{\scriptstyle\pm\,0.140}$ & $1.138\,{\scriptstyle\pm\,0.022}$ & $0.822\,{\scriptstyle\pm\,0.050}$ & $1.409\,{\scriptstyle\pm\,0.184}$ & $0.680\,{\scriptstyle\pm\,0.193}$ & $0.586\,{\scriptstyle\pm\,0.064}$ \\
\addlinespace[2pt]
\multirow{2}{*}{One spatial layer} & No & $2.377\,{\scriptstyle\pm\,0.172}$ & $1.128\,{\scriptstyle\pm\,0.035}$ & $0.799\,{\scriptstyle\pm\,0.025}$ & $1.709\,{\scriptstyle\pm\,0.265}$ & $0.740\,{\scriptstyle\pm\,0.248}$$^{\dagger}$ & $0.768\,{\scriptstyle\pm\,0.277}$ \\
 & Yes & $2.293\,{\scriptstyle\pm\,0.222}$ & $1.043\,{\scriptstyle\pm\,0.010}$ & $0.724\,{\scriptstyle\pm\,0.036}$ & $1.610\,{\scriptstyle\pm\,0.279}$ & $0.690\,{\scriptstyle\pm\,0.195}$ & $0.549\,{\scriptstyle\pm\,0.071}$ \\
\addlinespace[2pt]
\multirow{2}{*}{Three spatial layers} & No & $2.458\,{\scriptstyle\pm\,0.411}$ & $1.073\,{\scriptstyle\pm\,0.057}$ & $0.791\,{\scriptstyle\pm\,0.109}$ & $1.624\,{\scriptstyle\pm\,0.264}$ & $0.661\,{\scriptstyle\pm\,0.167}$ & $0.639\,{\scriptstyle\pm\,0.088}$ \\
 & Yes & $2.202\,{\scriptstyle\pm\,0.240}$ & $0.992\,{\scriptstyle\pm\,0.030}$ & $0.719\,{\scriptstyle\pm\,0.023}$ & $1.366\,{\scriptstyle\pm\,0.229}$ & $0.627\,{\scriptstyle\pm\,0.165}$ & $0.591\,{\scriptstyle\pm\,0.131}$ \\
\addlinespace[2pt]
Isotropic kernels & Yes & $2.385\,{\scriptstyle\pm\,0.209}$ & $1.106\,{\scriptstyle\pm\,0.034}$ & $0.740\,{\scriptstyle\pm\,0.045}$ & $1.433\,{\scriptstyle\pm\,0.209}$ & $0.697\,{\scriptstyle\pm\,0.165}$ & $0.655\,{\scriptstyle\pm\,0.091}$ \\
\bottomrule
\end{tabular*}

\end{table}

For the pointwise layers in \cref{fig:convolutions,tab:checker-all}, we take the central coefficients of each kernel and multiply them by the square root of the number of spatial positions in the kernel. With one spatial layer, we keep the first convolution and make the other two pointwise. For isotropic kernels, we average the weights at equal distances from the center at every forward pass. Each input and output channel pair then has two independent coefficients in one dimension and three in two dimensions.

Of the 210 runs, 209 finished with $\alpha=1$. On Burgers with one spatial layer and no GELUs, seed 0 restarted at update 7,736. We exclude this run with $\alpha=1/4$ from the comparison at $\alpha=1$. \Cref{fig:convolutions,tab:checker-all,tab:checker-depth} share the same 30 CNN runs with three convolutions. We train these models separately from those in \cref{tab:standard}.

\paragraph{Number of convolutions and attention.}
Each additional convolution precedes attention and has a GELU. In \cref{tab:checker-core}, we initialize the pointwise layers separately and use seeds 0, 101 and 202. Only the last row uses attention. No run restarted.

\begin{table}[!ht]
\begin{minipage}[t]{0.555\linewidth}
\centering
\caption{Test relative $L^2$ error (\%) by number of convolutions over five seeds. Bold indicates the lowest mean in each row.}
\label{tab:checker-depth}
\tabstyle\setlength{\tabcolsep}{1pt}
\begin{tabular*}{\linewidth}{@{\extracolsep{\fill}}lcccc@{}}
\toprule
Convolutions & 3 & 4 & 5 & 6 \\
\midrule
Navier--Stokes & $2.202\,{\scriptstyle\pm\,0.240}$ & $1.979\,{\scriptstyle\pm\,0.290}$ & $\mathbf{1.883}\,{\scriptstyle\pm\,0.212}$ & $1.942\,{\scriptstyle\pm\,0.401}$ \\
Darcy & $0.992\,{\scriptstyle\pm\,0.030}$ & $0.960\,{\scriptstyle\pm\,0.034}$ & $0.916\,{\scriptstyle\pm\,0.050}$ & $\mathbf{0.858}\,{\scriptstyle\pm\,0.040}$ \\
Poisson & $0.719\,{\scriptstyle\pm\,0.023}$ & $\mathbf{0.688}\,{\scriptstyle\pm\,0.030}$ & $0.702\,{\scriptstyle\pm\,0.041}$ & $0.718\,{\scriptstyle\pm\,0.044}$ \\
Allen--Cahn & $\mathbf{1.366}\,{\scriptstyle\pm\,0.229}$ & $1.457\,{\scriptstyle\pm\,0.301}$ & $1.546\,{\scriptstyle\pm\,0.233}$ & $1.424\,{\scriptstyle\pm\,0.172}$ \\
Burgers & $\mathbf{0.627}\,{\scriptstyle\pm\,0.165}$ & $0.677\,{\scriptstyle\pm\,0.292}$ & $0.744\,{\scriptstyle\pm\,0.263}$ & $0.700\,{\scriptstyle\pm\,0.237}$ \\
Diff.--react. & $\mathbf{0.591}\,{\scriptstyle\pm\,0.131}$ & $0.666\,{\scriptstyle\pm\,0.286}$ & $0.732\,{\scriptstyle\pm\,0.323}$ & $0.698\,{\scriptstyle\pm\,0.204}$ \\
\bottomrule
\end{tabular*}

\end{minipage}\hfill
\begin{minipage}[t]{0.41\linewidth}
\centering
\caption{Local layers with and without attention. We report test relative $L^2$ error (\%) over three seeds. Bold indicates the lowest mean.}
\label{tab:checker-core}
\tabstyle\setlength{\tabcolsep}{1pt}\renewcommand{\arraystretch}{1.1}
\begin{tabular*}{\linewidth}{@{\extracolsep{\fill}}lcc@{}}
\toprule
Checker & Navier--Stokes & Darcy \\
\midrule
Pointwise, affine & $2.477\,{\scriptstyle\pm\,0.212}$ & $1.146\,{\scriptstyle\pm\,0.021}$ \\
Pointwise, MLP & $2.412\,{\scriptstyle\pm\,0.131}$ & $1.144\,{\scriptstyle\pm\,0.031}$ \\
\addlinespace[2pt]
Spatial, affine & $2.569\,{\scriptstyle\pm\,0.413}$ & $1.094\,{\scriptstyle\pm\,0.045}$ \\
CNN & $\mathbf{2.286}\,{\scriptstyle\pm\,0.229}$ & $1.014\,{\scriptstyle\pm\,0.045}$ \\
\addlinespace[2pt]
CNN with attention & $2.309\,{\scriptstyle\pm\,0.301}$ & $\mathbf{1.000}\,{\scriptstyle\pm\,0.033}$ \\
\bottomrule
\end{tabular*}

\end{minipage}
\end{table}

\clearpage
\section{Recurrent Neural Operators}
\label[appendix]{app:recurrent-comparison}
We give the training and evaluation procedures for the two recurrent baselines in \cref{tab:standard}. We report the five-seed means and standard deviations from the original experiments.

\paragraph{SC-NO.}
Following \citet{he2026selfcomposing}, we apply the same pair of blocks one, two, three and four times in successive quarters of the training epochs. At each transition, we keep the weights, optimizer state and learning rate schedule. The final model applies eight blocks. For Burgers and diffusion--reaction we use the same rollout lengths as in \cref{tab:settings}. The mean error of 609.606\% on Allen--Cahn includes all five finite runs.

\paragraph{FNO-DEQ.}
We use the implementation of \citet{marwah2023equilibrium} with three FNO layers in the recurrent map and one more FNO layer before the projection. We retain the width and number of modes for each PDE. We unroll the first 300 training updates explicitly, then use Anderson acceleration with damped phantom gradients. On Darcy, Poisson and Allen--Cahn, we use at most 32 solver iterations, eight warm-up compositions, damping 0.5 and one phantom step. On Navier--Stokes we use at most 24 iterations, twelve warm-up compositions, damping 0.8 and three phantom steps. The absolute tolerance is $10^{-9}$.

\section{Applying CONO to Different Neural Operators}
\label[appendix]{app:interfaces}
At depth 8 in \cref{tab:standard}, we compare each operator with eight distinct blocks to the same operator with CONO using four passes of two shared blocks. The operators differ in how they form $I_k$ and which features they project in \cref{eq:predict,eq:relax}. We use a spatially constant normalized pass index $\tau_k=(k-1)/(K-1)$. F-FNO, Transolver and GNOT add a bias-free $1\times1$ projection of $\tau_k$ to the lifted features. We initialize this projection to zero.

\paragraph{FNO~+~CONO.}
We append the normalized pass index $\tau_k$ as a constant channel to $x$ before lifting. We remove any padding from the state $z_k$ to obtain the features $c_k$ for the projection and the checker. As in NeuralOperator~\citep{duruisseaux2026fno}, each FNO block uses a spectral convolution, a local linear skip, a channel MLP and a gated skip. As in FNO, we omit the GELUs following the spectral and channel skip additions only at the final block application, at depth $2K$.

\paragraph{F-FNO~+~CONO.}
We use the regular-grid model of \citet{tran2023factorized} with width 64 and twelve modes per axis. Each layer applies a Fourier transform along each axis, sums the results in physical space and applies a feedforward network. We add the resulting backcast to the residual state. The residual state goes to the next pass, while the last layer's backcast goes to both the projection and the checker. \Cref{eq:relax} updates the residual state and the backcast separately.

\paragraph{Transolver~+~CONO.}
We use the structured-grid model of \citet{wu2024transolver} with width 128, eight heads and 64 slices. The input projections in Physics-Attention use $3\times3$ kernels. The positional features give the distances to an $8\times8$ reference grid. We use the spatial tokens for both the next pass and the checker. We apply the final normalization and MLP after each pass. On Darcy, we standardize permeability with its training mean and standard deviation. Let $\mu$ denote the mean training pressure and $\eta$ its standard deviation plus $10^{-8}$. For Transolver~+~CONO, we add $\mu/\eta$ to the projected value before applying the boundary mask. The denormalization $D$ multiplies the result by $\eta$. The checker receives the pressure divided by the root mean square of the training pressures.

\paragraph{GNOT~+~CONO.}
We use width 64, four attention heads, two geometric experts, a feedforward expansion factor of four and three-layer input and output MLPs~\citep{hao2023gnot}. The query encoder receives the coordinates. The function branch receives the coordinates and input fields. Each block applies cross-attention to the function branch, self-attention and the two expert transformations with geometry-dependent weights. We arrange the query features on the spatial grid and use them for the next pass, the projection and the checker.

\paragraph{Training on Darcy.}
For F-FNO and GNOT, we use AdamW and the batch size, learning rate and schedule of \cref{tab:settings}. For Transolver and Transolver~+~CONO, we use a batch size of four and the OneCycleLR schedule and clip the gradient norm at 0.1. We add the relative error in each of the two spatial derivatives to the solution loss with weight 0.1.


\end{document}